%% file: main.tex
\pdfoutput=1
\documentclass[conference]{IEEEtran}
\usepackage{times}
\usepackage{amsmath}
\usepackage[numbers]{natbib}
\usepackage[bookmarks=true]{hyperref}
\usepackage{xcolor}
\usepackage{graphicx}
\usepackage{booktabs}
\usepackage{array}
\usepackage{tabularx}
\hypersetup{pdftitle={CoEvoDAgger: A Self-Improving Agentic DAgger Framework for Robot Manipulation},
  pdfauthor={Hangtian Hu, Zhekai Wang, Hongcheng Wang, Yan Shen, Shutian Zheng, Jiafeng Xu, Xiaoqi Li, Nuowei Han, Shui Jie, Ruihai Wu, Hao Dong}}

\newcolumntype{Y}{>{\centering\arraybackslash}X}
\definecolor{LegacyFg}{HTML}{475569}
\definecolor{LegacyHdrBg}{HTML}{F1F5F9}
\definecolor{SubRule}{HTML}{D8DEE9}
\definecolor{GroupRule}{HTML}{94A3B8}
\newcommand{\nacell}{\textcolor{LegacyFg}{--}}
\newcommand{\tblband}[3]{{\setlength{\fboxsep}{1.8pt}\colorbox{#1}{\makebox[\dimexpr#2-3.6pt\relax][l]{#3}}}}

\begin{document}

\title{CoEvoDAgger: A Self-Improving Agentic DAgger Framework for Robot Manipulation}

\author{\authorblockN{Hangtian Hu$^{1*}$, Zhekai Wang$^{1,2*}$, Hongcheng Wang$^{1,2*}$, Yan Shen$^{1,2*}$, Shutian Zheng$^{1,2}$, Jiafeng Xu$^{1}$,\\
Xiaoqi Li$^{1,2}$, Nuowei Han$^{1,2}$, Shui Jie$^{1,2}$, Ruihai Wu$^{3}$, Hao Dong$^{1,2\dagger}$}
\authorblockA{$^{1}$CFCS, School of Computer Science, Peking University \quad $^{2}$QYRO \quad $^{3}$UC Berkeley\\
$^{*}$Equal contribution \quad $^{\dagger}$Corresponding author}}
\maketitle

\input{tex/0_abs}
\input{tex/1_intro}
\input{tex/2_relate}
\input{tex/3_method}
\input{tex/4_exp}
\input{tex/5_conclu}

\bibliographystyle{plainnat}
\bibliography{references}

\end{document}

%% file: tex/0_abs.tex
\begin{abstract}

Pretrained vision-language-action (VLA) policies often fail to recover once compounding errors push them into out-of-distribution states. DAgger addresses this distribution shift through expert interventions, but online human takeover is hard to scale. Replacing humans with agentic teachers in simulation raises two challenges. Unlike a human expert, an imperfect teacher makes mistakes during recovery and struggles to adapt across failures with static knowledge. Meanwhile, when the teacher takes over the rest of the episode, its programmatic trajectories diverge from the student's pretrained distribution, and fine-tuning on them degrades prior skills. We introduce CoEvoDAgger, an agentic DAgger framework that addresses both challenges in a single loop, co-evolving the teacher and a standalone student without online human supervision. Because recovery involves trial and error, CoEvoDAgger builds a reversible exploration tree where the teacher tries repairs, fails, and backtracks. Contrasting successful and failed branches from the same simulator snapshot turns these errors into reusable skills and code. To minimize intervention and distribution mismatch, the same tree alternates takeover with reversible handback, returning control to the student once a local failure is fixed and stepping in again only at new failures. Successfully recovered trajectories then update the student through agentic, retention-aware fine-tuning. On RoboCasa365, continual teacher evolution achieves higher correction success on transfer tasks at lower API cost than a static teacher, and the standalone $\pi_{0.5}$ student improves out-of-distribution success on eight target tasks while preserving retention-task performance. In real-world drawer and bowl-stacking tasks trained through digital twins, the CoEvoDAgger policy improves end-to-end drawer success and grasp success over a co-trained policy without DAgger.

\end{abstract}

%% file: tex/1_intro.tex
\section{Introduction}

\begin{figure*}[t]
  \centering
  \includegraphics[width=0.95\textwidth]{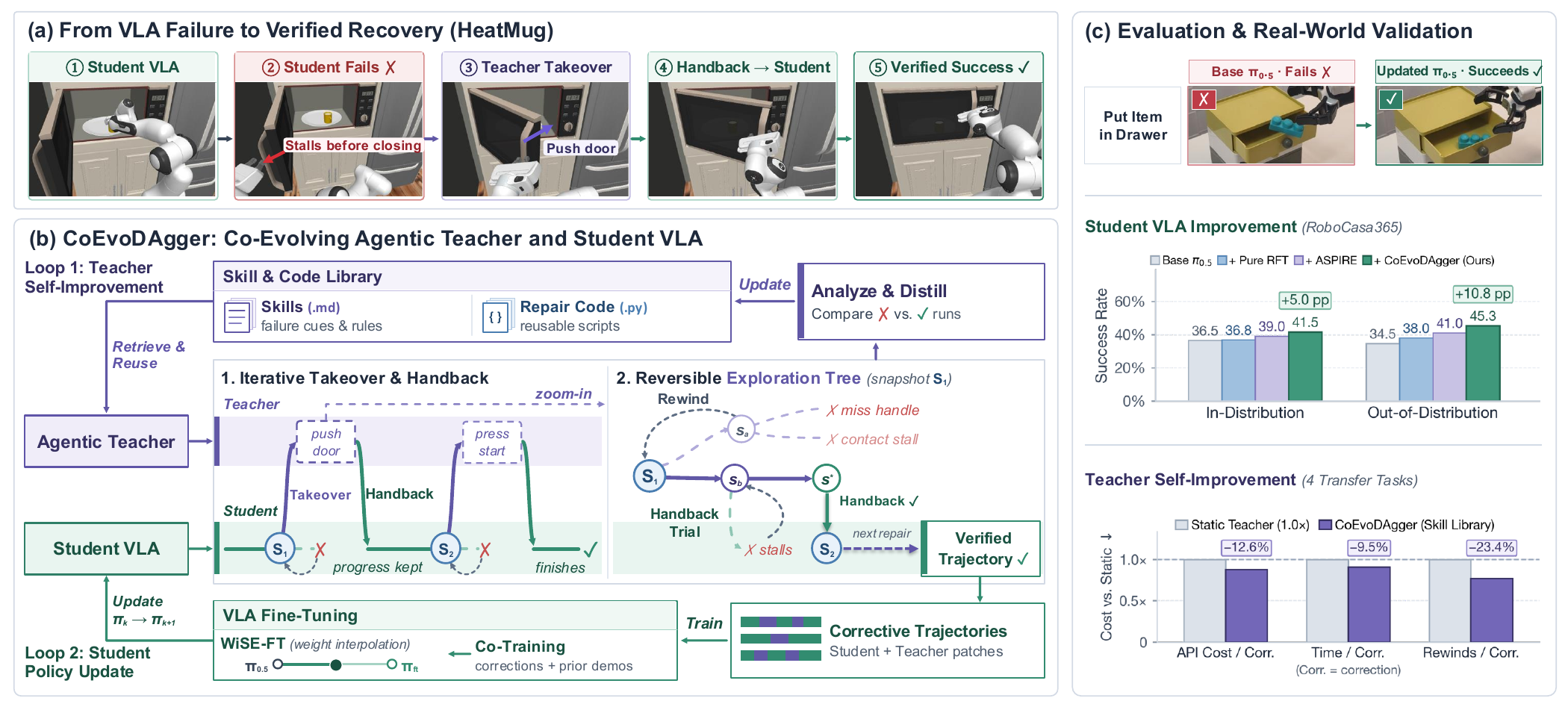}
  \vspace{-3mm}
  \caption{\textbf{Overview of CoEvoDAgger.} \textbf{(a)}~Example recovery episode on RoboCasa365 (\texttt{HeatMug}): after the student stalls before closing the microwave door, the teacher takes over from a saved simulator snapshot to push the door, then hands control back to the student to finish the task. \textbf{(b)}~Dual-loop co-evolution: within a reversible exploration tree, the teacher alternates between takeover and handback, backtracking after failed repairs or stalled handbacks. Contrasting successful and failed branches from the same snapshot updates a reusable skill and code library (\emph{Loop~1}), while verified trajectories update the standalone student through retention-aware fine-tuning (\emph{Loop~2}). \textbf{(c)}~Real-world comparison before and after CoEvoDAgger training, and student and teacher gains on RoboCasa365.}
  \label{fig:teaser}
  \vspace{-3mm}
\end{figure*}

Pretrained vision-language-action (VLA) policies perform well on in-distribution trajectories, but they often fail to recover once execution errors push them into out-of-distribution states. DAgger addresses this covariate shift by querying an expert on learner-visited states~\citep{ross2011dagger}, yet human-in-the-loop variants rely on an operator to monitor rollouts and take over online~\citep{kelly2019hgdagger}. Simulated recovery methods remove online teleoperation by running scripted or programmatic controllers from failure states to finish episodes~\citep{wang2026simpt,teng2026agenticteacher}, while teacher--student methods such as ESI return control to the student for joint deployment~\citep{cai2026esi}.

Automating DAgger with an LLM-based agentic teacher raises two challenges. First, unlike a human expert who usually fixes a failure in one pass, the agentic teacher is imperfect. Its repairs often fail, so recovery requires search, and a teacher with static knowledge repeats mistakes as failures shift across task episodes and DAgger rounds. Second, interventions must stay small. Full-episode takeover produces programmatic trajectories that diverge from the student's pretrained distribution, and naive fine-tuning on mixed teacher and student trajectories degrades prior skills. Addressing both requires deciding where the teacher takes over and when it hands control back, letting the teacher learn from its own failed attempts, and letting the student learn from mixed trajectories without forgetting.

We introduce \textbf{CoEvoDAgger}, an agentic DAgger framework that co-evolves the teacher and a standalone student without online human supervision (Fig.~\ref{fig:teaser}). Our key idea is to let the imperfect teacher fail safely and intervene only where needed. When the student fails, the teacher takes over from a simulator snapshot that preserves the student's valid progress. Instead of expecting one perfect fix, it searches for local repairs over a reversible \textbf{exploration tree} with different repair tools or programs, building on repairs that succeed and backtracking from those that fail. After each repair, a \textbf{reversible handback} runs the student alone to test whether it can continue, incurring no teacher API cost. Valid student progress joins the recovery path and the teacher steps in again only at the next failure, while a stalled or repair-undoing handback is reverted. Teacher segments thus stay as short as the student allows, keeping recovered trajectories close to the student's own distribution.

The same tree also tells each learner what to learn. Because successful and failed attempts start from the same snapshot, comparing them acts as a controlled experiment that reveals which cue, repair, or handback timing made the difference. The teacher writes these lessons down as reusable rules and code, tests them on saved failure snapshots, and keeps only those that work, so later episodes build on accumulated experience rather than starting from scratch. From the tree, the student uses only successful recoveries, which consist mostly of its own actions plus short teacher repairs. An iterative fine-tuning agent updates the student alongside prior demonstrations, emphasizing repairs while adjusting training choices and constraining weights to preserve prior skills. Standalone rollouts of the updated student then expose remaining failures and later-stage bottlenecks, driving the next round for both learners.

We evaluate CoEvoDAgger on RoboCasa365~\citep{nasiriany2026robocasa365} with a pretrained $\pi_{0.5}$ student~\citep{black2025pi05}. After two DAgger rounds, the standalone student improves success on eight target tasks by $+5.0$\,pp in seen kitchens and $+10.8$\,pp in held-out kitchens, and it also improves on four retention tasks that receive no new data. In contrast, full-takeover data and naive fine-tuning both reduce average retention-task success. On four unseen transfer tasks, the continually updated teacher reaches higher correction success than a static teacher while spending $12.6\%$ less API cost per correction. Finally, we train two real-world manipulation tasks in digital twins and deploy the resulting policies on a physical robot, where CoEvoDAgger completes $20\%$ of drawer episodes while a co-trained policy without DAgger completes none.

In summary, our contributions are threefold:
\begin{itemize}
\item We propose \textbf{CoEvoDAgger}, an agentic DAgger framework in which an LLM-based teacher and a standalone VLA student improve together from the same recovery process, without online human supervision.
\item We introduce a reversible exploration tree with handback that lets an imperfect teacher search for local repairs with minimal intervention, together with contrastive teacher evolution that turns failed attempts into verified, reusable skills, and retention-aware fine-tuning that learns from mixed teacher--student trajectories without forgetting prior skills.
\item We conduct extensive experiments in simulation and on a physical robot. On RoboCasa365, CoEvoDAgger improves standalone success on held-out kitchens by $+10.8$\,pp without forgetting, and the evolving teacher reduces the API cost per correction on unseen tasks by $12.6\%$. Through digital-twin training, the gains carry over to real-world long-horizon manipulation.
\end{itemize}

%% file: tex/2_relate.tex
\section{Related Work}
\label{sec:related}

\paragraph{Interactive and Automated DAgger}
DAgger~\citep{ross2011dagger} reduces covariate shift by querying an expert on learner-visited states, and interactive methods such as HG-DAgger~\citep{kelly2019hgdagger} and ThriftyDAgger~\citep{hoque2022thriftydagger} rely on human takeover during rollouts. To remove online human intervention, TILDE~\citep{lu2026tilde} queries a frozen teacher policy, while SimPT~\citep{wang2026simpt} recovers from progress-graph snapshots using a scripted expert. Closer to our setting, Agentic-Teacher~\citep{teng2026agenticteacher} runs programmatic controllers to finish episodes from selected failure states for VLA post-training. CoEvoDAgger instead runs reversible handback after local recovery programs and updates a reusable recovery library across episodes from branching search.

\paragraph{Self-Improving Embodied Agents}
Recent embodied agents improve across episodes by building libraries of reusable code and text skills~\citep{wang2024voyager}. ASPIRE~\citep{lu2026aspire} transfers repair skills to unseen-task program synthesis, while Recursia~\citep{chen2026recursia}, RoboSkill~\citep{xie2026roboskill}, and EmbodiedEvo~\citep{li2026embodiedevo} update executable modules from rollout experience. Those methods evolve agents that control the robot directly at test time. CoEvoDAgger instead evolves a DAgger teacher for standalone VLA post-training by comparing successful and failed branches from the same snapshot.

\paragraph{Teacher--Student Co-Evolution and Policy Retention}
ESI~\citep{cai2026esi} uses teacher corrections and student continuations to jointly update teacher guidance, a shared skill library, and the VLA for joint deployment. X-Harness~\citep{lai2026xharness} instead improves policy code and tool use around frozen action models. Because CoEvoDAgger deploys the updated student without the teacher, it trains on recovered trajectories using segment weighting~\citep{liu2023sirius} and weight-space interpolation~\citep{wortsman2022wiseft} to keep prior motor skills.

%% file: tex/3_method.tex
\section{Method}
\label{sec:method}

\subsection{Problem Setup and Overview}
\label{sec:method-overview}
The student $\pi_\theta$ maps an instruction and onboard RGB and
proprioceptive observations to action chunks, and runs without the teacher at
test time. The teacher is a frozen LLM agent with a tool harness and an
evolving library $\mathcal M_k$ of skills and code, and acts only during data
collection in simulation.
Let $R(\tau)\in\{0,1\}$ indicate whether a path $\tau$ ends in task success.
Following DAgger~\citep{ross2011dagger}, corrections are collected where the
current student fails. Each round $k\ge 0$ (Fig.~\ref{fig:teaser}b) first rolls
out $\pi_{\theta_k}$ without the teacher and gathers the failed episodes
($R=0$) into $\mathcal F_k$. For each failure, the teacher takes over at a
snapshot selected by a failure monitor (Sec.~\ref{sec:method-formulation}) and
grows a reversible exploration tree $T$ (Sec.~\ref{sec:method-correction}). If
the recovered path of $T$ is verified to be physically reproducible, its
teacher repairs and the student's own continuations are stored as
$C(T)=\{\tau\}$; otherwise $C(T)=\emptyset$. The round aggregates these
trajectories for student training and updates the library from the same set of
trees $\mathcal T_k$:
\begingroup
\setlength{\abovedisplayskip}{3.5pt plus 1pt minus 1pt}
\setlength{\belowdisplayskip}{3.5pt plus 1pt minus 1pt}
\setlength{\abovedisplayshortskip}{2.5pt plus 1pt minus 1pt}
\setlength{\belowdisplayshortskip}{2.5pt plus 1pt minus 1pt}
\begin{align*}
 D_{\mathrm{corr}}^{(k+1)} &= D_{\mathrm{corr}}^{(k)} \cup
   {\textstyle\bigcup_{T\in\mathcal T_k}} C(T), \\
 \mathcal M_{k+1} &= \mathrm{Revise}(\mathcal M_k,\mathcal T_k),
\end{align*}
\endgroup
starting from policy $\pi_{\theta_0}$, initial library $\mathcal M_0$, and
$D_{\mathrm{corr}}^{(0)}=\emptyset$.

The key design choice is that one recovery process serves both learners
asymmetrically. From the recovery trees, the student uses only verified, low-intervention
trajectories and updates via agentic, retention-aware fine-tuning
(Sec.~\ref{sec:method-student}). The teacher additionally learns
from failed branches that the student never sees, contrasting them with
successful branches from the same snapshot (Sec.~\ref{sec:method-teacher}).
Rollouts of the updated student then expose remaining failures and later-stage
bottlenecks, coupling both updates across rounds.

\subsection{Failure-Aware Takeover}
\label{sec:method-formulation}
Taking over too late traps the teacher in unrecoverable states, whereas taking
over too early overwrites valid student behavior. Unlike human-in-the-loop
DAgger, where an operator decides when to intervene, our system must detect
failure onset automatically. During data collection, our failure monitor runs
two complementary checks on each episode of $\mathcal F_k$.

First, a learned risk predictor forecasts impending collapse from the student's
frozen multi-view visual tokens, proprioception, and recent action chunks,
using stage-conditioned attention pooling and FiLM modulation to estimate the
continuation failure probability $r_t\in[0,1]$. Rather than relying on human
annotations or noisy episode outcomes, we supervise $r_t$ offline by rolling
out $\pi_{\theta_0}$ multiple times from intermediate states and recording
their failure rates, pinpointing where recoverability drops. Second,
lightweight task-agnostic monitors read native simulator contact and joint
states at each step to catch immediate physical breakdowns, including dropped
objects, lost sub-stage progress, and prolonged stalls. When either check
alerts at $t_{\mathrm{alert}}$, we set the takeover root $s_{t_0}$ to the latest low-risk snapshot,
preserving the student's valid prefix while starting the teacher from a clean
state.

\begin{table}[t]
\centering
\caption{\textbf{Agentic teacher tool suite.} The core harness stays fixed across episodes, while the library $\mathcal M_k$ of rules and skills evolves under a frozen LLM.}
\vspace{-3mm}
\label{tab:tools}
\scriptsize
\setlength{\tabcolsep}{2.6pt}
\setlength{\aboverulesep}{0pt}
\setlength{\belowrulesep}{0pt}
\setlength{\extrarowheight}{0pt}
\renewcommand{\arraystretch}{1.0}
\newcolumntype{G}{!{\color{GroupRule}\vrule width 0.5pt}}
\newcolumntype{S}{!{\color{SubRule}\vrule width 0.35pt}}
\begin{tabularx}{\columnwidth}{@{}lG>{\raggedright\arraybackslash\hsize=1.03\hsize}XS>{\raggedright\arraybackslash\hsize=0.97\hsize}X@{}}
\toprule
Module & Interface / Primitives & Role in Loop \\
\midrule
\multicolumn{3}{@{}l@{}}{\tblband{LegacyHdrBg}{\columnwidth}{\textit{Fixed Core Harness (static across episodes)}}} \\
\textbf{Perception} & Onboard RGB-D \& proprioception & Ground 3D scene \& check state \\
\textbf{Tree Search} & $s_{t_0}$: commit, restore, backtrack & Drive reversible exploration tree \\
\textbf{Execution}  & Low-level Python control primitives & Run short local repair programs \\
\textbf{Handback}   & Zero-cost student trial \& monitor & Keep partial progress or rollback \\
\midrule
\multicolumn{3}{@{}l@{}}{\tblband{LegacyHdrBg}{\columnwidth}{\textit{Evolving Library $\mathcal M_k$ (updated by reflective coach)}}} \\
\textbf{Rules} & Object-agnostic cues \& triggers & Guide diagnosis, repair, handback \\
\textbf{Skills} & Snapshot-verified Python code & Loaded only on matching triggers \\
\bottomrule
\end{tabularx}
\vspace{-3mm}
\end{table}

\subsection{Reversible Exploration Tree and Handback}
\label{sec:method-correction}
Unlike a human expert who typically fixes a mistake in one pass, an agentic
teacher is imperfect and may miss a handle, slip, or overshoot during a repair.
Failed attempts must therefore be undone so they neither corrupt scenes nor
pollute student training. Meanwhile, control should return to the
student once local failure is resolved, because full-episode takeover
inflates API cost, shifts trajectories away from student's distribution, and
thus hurts learning. To support safe trial-and-error exploration with
minimal intervention, we represent recovery as a \textbf{reversible
exploration tree} $T$ rooted at $s_{t_0}$, where nodes store simulator
snapshots for rollback and edges record observations, actions, and the active
controller.

\textbf{Reversible Tree Search.} Rather than executing a single irreversible
rollout, the teacher actively drives tree search through visual feedback
(Table~\ref{tab:tools}). At the current node, it grounds 3D geometry from
onboard RGB-D and proprioception, then synthesizes and executes a short repair
program over low-level control primitives and skills in $\mathcal M_k$. As
physical repairs often succeed partially before overshooting or slipping, the
teacher can commit either the final state or an earlier clean snapshot salvaged
mid-attempt as a new child node. If an attempt fails, the simulator restores the current node so the teacher can diagnose the visual outcome and revise its program, or backtracks to an earlier ancestor to explore an alternative strategy. Progress thus builds cleanly step by step, while failed branches stay logged as paired negatives for Sec.~\ref{sec:method-teacher}.

\textbf{Handback Timing.} Returning control to the student early saves teacher
API cost and limits distribution shift from programmatic repairs, yet returning
too early lets the student stall or undo the repair. Predicting whether the
student can resume from a static state is unreliable, whereas testing the
student alone incurs zero teacher API cost and can be undone losslessly; we
therefore test handback directly inside $T$. From a newly committed node $s$
with path $p$, we run the student alone under the failure monitor to obtain a
trial segment $\eta$:
\begingroup
\setlength{\abovedisplayskip}{2.5pt plus 0.5pt minus 1pt}
\setlength{\belowdisplayskip}{2.5pt plus 0.5pt minus 1pt}
\setlength{\abovedisplayshortskip}{2pt plus 0.5pt minus 1pt}
\setlength{\belowdisplayshortskip}{2pt plus 0.5pt minus 1pt}
\[
  p'=\left\{\begin{array}{lll}
  p\oplus\eta          & R(p\oplus\eta)=1          & \mbox{(solved)},\\
  p\oplus\eta_{1:\ell} & R(p\oplus\eta)=0,\ \ell>0 & \mbox{(partial)},\\
  p                    & R(p\oplus\eta)=0,\ \ell=0 & \mbox{(rollback)},
  \end{array}\right.
\]
\endgroup
where $\oplus$ denotes path concatenation and $\eta_{1:\ell}$ is the valid
student prefix before stalling, identified from the failure monitor and
proprioception ($\ell=0$ on no progress). Rather than
requiring the student to finish the episode at once, the
partial case commits $\eta_{1:\ell}$ into $T$ and invokes the teacher again
only at the next bottleneck, turning long-horizon recoveries into interleaved
native student segments and short local repairs. On rollback, the simulator
restores $s$ so the teacher can continue repairing or backtrack without losing
prior progress. Each episode thus minimizes teacher intervention,
cutting API cost while keeping trajectories close to the student's
distribution.

\input{tex/table_main}

\begin{table*}[t]
\centering
\vspace{1mm}
\caption{\textbf{Round~1 component ablations.} \textbf{(a)}~Recovery components on 3 target tasks with 30 trajectories per task. \textbf{(b)}~Fine-tuning recipes on the same Round~1 data pool with 30 trajectories per task, evaluated on 8 target and 4 retention tasks. Target SR and Ret.\ SR are success rates (\%) averaged over ID and OOD trials. Best in \textbf{bold}, second \underline{underlined}.}
\vspace{-3mm}
\label{tab:ablation}
\scriptsize
\setlength{\aboverulesep}{0pt}
\setlength{\belowrulesep}{0pt}
\setlength{\extrarowheight}{1.2pt}
\renewcommand{\arraystretch}{1.08}
\newcolumntype{G}{!{\color{GroupRule}\vrule width 0.5pt}}
\newcolumntype{S}{!{\color{SubRule}\vrule width 0.35pt}}
\scalebox{1}{\begin{minipage}[t]{\columnwidth}
\centering
\textbf{(a) Teacher Recovery Ablation}\\[2pt]
\setlength{\tabcolsep}{1.8pt}
\begin{tabularx}{\linewidth}{@{}lGYSYSYSY@{}}
\toprule
Variant & Corr.\ SR$\uparrow$ & Cost (\$)$\downarrow$ & Target SR$\uparrow$ & Ret.\ SR$\uparrow$ \\
\midrule
Base VLA ($\pi_{0.5}$)      & \nacell & \nacell & 53.67 & 37.25 \\
\textbf{CoEvoDAgger (Full)} & \textbf{81.8} & \textbf{1.13} & \textbf{65.67} & \textbf{41.00} \\
w/o Handback                & 48.6 & \underline{1.65} & \underline{64.33} & 36.50 \\
w/o Monitor \& Handback     & \underline{53.5} & 2.06 & 57.67 & 35.50 \\
w/o Rollback / Branching      & 11.2 & 2.64 & 60.67 & \underline{40.00} \\
\bottomrule
\end{tabularx}
\end{minipage}\hspace{\columnsep}\begin{minipage}[t]{\columnwidth}
\centering
\textbf{(b) Student Fine-Tuning Ablation (\%)}\\[2pt]
\setlength{\tabcolsep}{2.5pt}
\begin{tabularx}{\linewidth}{@{}lGYSY@{}}
\toprule
Fine-Tuning Strategy & Target SR$\uparrow$ & Ret. SR$\uparrow$ \\
\midrule
Base VLA                    & 35.50 & \underline{37.25} \\
Naive SFT                   & 30.75 & 31.25 \\
Handback-Weighted SFT       & 37.88 & 37.00 \\
Null-Space Proj.\ (NSP)     & \underline{40.50} & \textbf{39.00} \\
\textbf{WiSE-FT (Mod.-Spec.)} & \textbf{41.13} & 37.00 \\
\bottomrule
\end{tabularx}
\end{minipage}}
\vspace{-2mm}
\end{table*}

\textbf{End-to-End Verification.} Although recovery branches across attempts
and controller switches, the student should learn only from physically
realizable, uninterrupted rollouts. We therefore extract the winning
root-to-leaf action sequence, including the student's prefix, and re-execute it
deterministically from the initial state without snapshot restores. A path
enters $D_{\mathrm{corr}}^{(k+1)}$ only if it reproduces task success with
step-by-step agreement on physical states and termination flags, yielding at
most one verified trajectory per episode.

\subsection{Contrastive Teacher Evolution}
\label{sec:method-teacher}
Because successful and failed branches in each tree $T\in\mathcal T_k$ diverge
from the same simulator snapshot, they form controlled pairs from identical
physical states. To implement $\mathrm{Revise}(\mathcal M_k,\mathcal T_k)$,
the frozen LLM acts as a reflective coach across episode batches, comparing paired branches and their visual histories to
isolate which cue, repair, or handback timing resolved the failure.
To transfer across tasks, the coach distills each lesson into an
object-agnostic diagnostic rule and an executable Python skill paired with a
failure-mode trigger (Table~\ref{tab:tools}). After testing candidates on saved
failure snapshots, the library integrates verified updates by merging
overlapping skills, refining triggers, and retiring weak entries rather than
growing unboundedly. During recovery, skills are loaded only when their
triggers match, keeping context compact while transferring experience to new
transfer tasks.

\subsection{Retention-Aware Student Learning}
\label{sec:method-student}
\textbf{Selective Supervision and Co-Training.}
Even with minimal intervention, naive fine-tuning on full recovered
trajectories degrades both task performance and prior skills. Each verified
path $\tau\in C(T)$ therefore supervises only teacher repairs and the final
student continuation, discarding pre-failure drift, stalls, and failed
branches. Segment weights emphasize repairs and handback transitions, while
loss masks truncate action chunks at controller switches and ignore inactive
teacher dimensions. To avoid compounding drift across rounds, we restart from
$\theta_0$ and co-train on base successes $D$ of $\pi_{\theta_0}$:
\begingroup
\setlength{\abovedisplayskip}{3.5pt plus 1pt minus 1pt}
\setlength{\belowdisplayskip}{3.5pt plus 1pt minus 1pt}
\setlength{\abovedisplayshortskip}{2.5pt plus 1pt minus 1pt}
\setlength{\belowdisplayshortskip}{2.5pt plus 1pt minus 1pt}
\[
 \mathcal L_k(\theta)=(1-\lambda)\mathcal L_D(\theta)
                  +\lambda\mathcal L_{D_{\mathrm{corr}}^{(k+1)}}(\theta),
\]
\endgroup
where both terms use the masked flow-matching
loss~\citep{lipman2023flowmatching}.

\textbf{Agentic Fine-Tuning.}
Rather than hand-tuning post-training each round, an iterative fine-tuning
agent balances learning new recoveries against preserving prior skills. Across
iterations, it diagnoses under-learning versus forgetting, adjusts data mixing
($\lambda$) and adaptation capacity (e.g., module freezing,
LoRA~\citep{hu2022lora}, and $\ell_2$ regularization toward
$\theta_0$~\citep{li2018l2sp}), and distills verified choices into reusable
skills. In practice, the resulting recipe freezes the vision encoder, adapts
the vision-language backbone with LoRA alongside the action expert, and
interpolates weights with $\theta_0$ via modality-specific
WiSE-FT~\citep{wortsman2022wiseft} to obtain $\pi_{\theta_{k+1}}$: a stronger
update on LoRA captures recovery decisions, while a conservative update on the
action expert preserves motor control.

%% file: tex/table_main.tex
\begin{table*}[t]
\centering
\caption{\textbf{Main results on RoboCasa365 after two DAgger rounds.} Success rates (\%) of the standalone $\pi_{0.5}$ student, evaluated without the teacher, reported as ID / OOD with 50 trials per split and task. Ret.\ Avg is averaged over the 4 retention tasks. All fine-tuned methods use 60 new trajectories per target task. Best fine-tuned result in \textbf{bold}, second \underline{underlined}.}
\vspace{-3mm}
\label{tab:main}
\scriptsize
\setlength{\tabcolsep}{1.8pt}
\setlength{\aboverulesep}{0pt}
\setlength{\belowrulesep}{0pt}
\setlength{\extrarowheight}{1.3pt}
\renewcommand{\arraystretch}{1.12}
\newcolumntype{G}{!{\color{GroupRule}\vrule width 0.55pt}}
\newcolumntype{S}{!{\color{SubRule}\vrule width 0.35pt}}
\newcolumntype{T}{>{\centering\arraybackslash\hsize=0.88\hsize}X}
\newcolumntype{M}{>{\centering\arraybackslash\hsize=1.32\hsize}X}
\scalebox{1}{\begin{tabularx}{\textwidth}{@{}lGTSTSTSTSTSTSTSTGMSMSM@{}}
\toprule
& \multicolumn{8}{cG}{8 RoboCasa365 Target Tasks (\texttt{ID / OOD}, \% $\uparrow$)} & \multicolumn{3}{c}{Summary (\texttt{ID / OOD}, \% $\uparrow$)} \\
\cmidrule{2-12}
Method &
\shortstack{\strut Drawer\\\strut to Ctr.} &
\shortstack{\strut Turn On\\\strut Micro.} &
\shortstack{\strut Setup\\\strut Mug} &
\shortstack{\strut Turn Off\\\strut Stove} &
\shortstack{\strut Close\\\strut Blender} &
\shortstack{\strut Heat\\\strut Mug} &
\shortstack{\strut Snack\\\strut Sorting} &
\shortstack{\strut Adjust\\\strut Heat} &
\shortstack{\strut 8-Task Avg\\\strut (\texttt{ID / OOD})} &
\shortstack{\strut $\Delta$ vs.\ Base\\\strut (\texttt{ID / OOD})} &
\shortstack{\strut Ret.\ Avg\\\strut (\texttt{ID / OOD})} \\
\midrule
Base VLA ($\pi_{0.5}$)                       & 60 / 62 & 24 / 24 & 42 / 40 & 28 / 24 & 16 / 10 & 46 / 28 & 56 / 70 & 20 / 18 & 36.5 / 34.5 & \nacell & 39.5 / 35.0 \\
\midrule
\quad + Pure RFT                 & 58 / \textbf{74} & \textbf{46} / \textbf{34} & \textbf{42} / 40 & \underline{26} / 20 & 12 / \underline{22} & 22 / 22 & \textbf{64} / \underline{76} & \underline{24} / 16 & 36.8 / 38.0 & $+0.3$ / $+3.5$ & \underline{35.0} / 34.0 \\
\quad + ASPIRE Full-Takeover     & \textbf{78} / \underline{70} & \underline{30} / \underline{32} & \underline{40} / \underline{42} & 18 / \textbf{26} & \textbf{20} / 16 & \underline{52} / \underline{44} & 52 / 72 & 22 / \underline{26} & \underline{39.0} / \underline{41.0} & \underline{$+2.5$} / \underline{$+6.5$} & 33.0 / \underline{38.5} \\
\quad \textbf{+ CoEvoDAgger (ours)} & \underline{76} / 68 & 28 / 24 & \underline{40} / \textbf{58} & \textbf{28} / \textbf{26} & \underline{14} / \textbf{26} & \textbf{54} / \textbf{52} & \underline{62} / \textbf{80} & \textbf{30} / \textbf{28} & \textbf{41.5} / \textbf{45.3} & \textbf{+5.0} / \textbf{+10.8} & \textbf{41.5} / \textbf{43.5} \\
\bottomrule
\end{tabularx}}
\end{table*}

%% file: tex/4_exp.tex
\section{Experiments}
\label{sec:exp}
Our experiments answer the following questions:
\begin{enumerate}
\item Does CoEvoDAgger improve the standalone student more than other uses of the same data budget, without forgetting prior skills? (Sec.~\ref{sec:exp-main})
\item How much do the exploration tree, handback, and retention-aware fine-tuning each contribute? (Sec.~\ref{sec:exp-main})
\item Does the evolving library make the teacher more successful and less costly on unseen tasks? (Sec.~\ref{sec:exp-selfimp})
\item Do the gains carry over to a physical robot through digital-twin training? (Sec.~\ref{sec:exp-real})
\end{enumerate}

\subsection{Experimental Setup}
\label{sec:exp-setup}
We evaluate on RoboCasa365~\citep{nasiriany2026robocasa365} with its pretrained $\pi_{0.5}$ student~\citep{black2025pi05} and a GPT-6.1~Sol teacher running in Codex. RoboCasa365 provides 2,500 pretraining kitchens, which we treat as in-distribution (ID), and 10 held-out kitchens, which we treat as out-of-distribution (OOD). We use 16 disjoint tasks. Eight \textbf{target tasks} receive teacher corrections, and three of them are also used for the recovery ablations. Four \textbf{retention tasks} are excluded from all training and measure forgetting. Four \textbf{transfer tasks} (\texttt{CloseFridge}, \texttt{PickPlaceCounterToCabinet}, \texttt{KettleBoiling}, and \texttt{SteamInMicrowave}) are unseen by the teacher during library construction and measure teacher evolution.

\textbf{Training protocol.} Correction collection and fine-tuning use only ID kitchens, with initial states disjoint from evaluation, and never access OOD kitchens. In each round, every fine-tuned student receives 30 new trajectories per target task and is co-trained with the same set of successful $\pi_{\theta_0}$ rollouts on the target tasks. No data from the retention tasks is used for training.

\textbf{Evaluation.} Each student is evaluated without the teacher over 50 ID and 50 OOD trials per task. We report the task success rate on the target tasks (\emph{Task SR}) and the average success rate on the retention tasks (\emph{Ret.\ Avg}), which together measure improvement, generalization, and forgetting. For the teacher, we report the correction success rate (\emph{Corr.\ SR}), defined as the fraction of invoked failure episodes that yield a replay-verified recovery. We also report the API cost (\emph{Cost}, at standard Codex pricing), wall-clock time (\emph{Time}), and number of snapshot rollbacks (\emph{Rew.}), each averaged per verified correction and including the cost of failed attempts.

\subsection{Main Results and Component Ablations}
\label{sec:exp-main}
\textbf{Standalone student improvement (Table~\ref{tab:main}).} We compare CoEvoDAgger after two DAgger rounds with \emph{Pure RFT}, which fine-tunes on the base policy's own successful rollouts, and \emph{ASPIRE Full-Takeover}~\citep{lu2026aspire}, an agentic baseline that solves full episodes programmatically. All three methods use the same number of new trajectories per task. CoEvoDAgger achieves the best result on every summary metric. It improves the target-task average by $+5.0$\,pp in ID kitchens (to $41.5\%$) and by $+10.8$\,pp in OOD kitchens (to $45.3\%$). It also raises retention-task success above the base $\pi_{0.5}$ to $41.5\%$ ID and $43.5\%$ OOD, a gain of $+5.25$\,pp averaged over both splits. Pure RFT only reinforces rollouts that the base policy can already solve. Its ID success barely changes ($+0.3$\,pp), and its retention success drops by $2.75$\,pp to $34.5\%$. ASPIRE Full-Takeover trains on fully programmatic episodes that shift the action distribution. It trails CoEvoDAgger by $2.5$\,pp ID and $4.3$\,pp OOD, and its ID retention drops by $6.5$\,pp ($33.0\%$ vs.\ $39.5\%$). Local handback keeps the recovered trajectories close to the student's own behavior and avoids this shift.

\textbf{Recovery ablations (Table~\ref{tab:ablation}a).} We ablate the recovery components in Round~1 on three representative target tasks and measure both the teacher and the resulting student. The full system achieves the best result on all four metrics. (1)~Disabling handback forces long programmatic takeovers, which raise the API cost from \$1.13 to \$1.65 per correction and lower retention success. (2)~Additionally removing the failure monitor causes the teacher to overwrite valid student prefixes, giving the largest drop in target success. (3)~Removing rollback and branching leaves the imperfect teacher stuck after irreversible slips. Correction success collapses from $81.8\%$ to $11.2\%$, and the cost per correction rises by $2.3\times$.

\textbf{Fine-tuning ablations (Table~\ref{tab:ablation}b).} We next fix the Round~1 data pool and vary only the fine-tuning recipe. (1)~Naive uniform fine-tuning reduces both target and retention success below the base $\pi_{0.5}$, because it also imitates pre-failure drift and abrupt controller switches. (2)~Adding our segment filtering and handback weighting raises target success above the base policy and brings retention back to nearly the base level. (3)~Null-space projection, which constrains weight updates to limit interference with prior skills, further improves both metrics and gives the highest retention success. (4)~Modality-specific WiSE-FT achieves the highest target success while keeping retention close to the base policy, and we use it in the final recipe.

\subsection{Teacher Evolution on Transfer Tasks}

\label{sec:exp-selfimp}
\begin{figure}[t]
\centering
\includegraphics[width=\columnwidth]{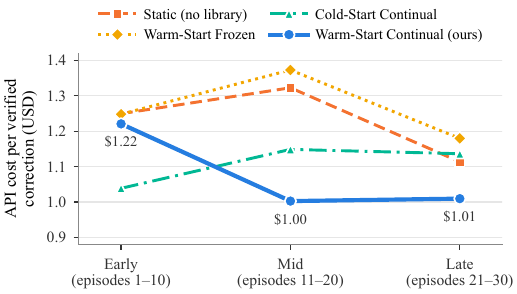}
\vspace{-5mm}
\caption{\textbf{Cross-task teacher learning curves.} API cost per verified correction in each 10-episode batch, pooled over the four transfer tasks. Labels give the values of Warm-Start Continual.}
\label{fig:selfimp-teacher}
\vspace{-2mm}
\end{figure}

\textbf{Cross-task teacher transfer (Table~\ref{tab:selfimp-frozen}, Fig.~\ref{fig:selfimp-teacher}).} We run 30 episodes per transfer task, split into three 10-episode batches (Early, Mid, and Late), under a matched per-episode token cap. We compare four teacher variants. \emph{Static} uses no library. \emph{Warm-Start Frozen} uses the library $\mathcal{M}_1$ built on the target tasks and keeps it fixed. \emph{Cold-Start Continual} and \emph{Warm-Start Continual} update the library online, starting from scratch or from $\mathcal{M}_1$, respectively. Aggregated over all episodes (Table~\ref{tab:selfimp-frozen}), both continual variants match or outperform \emph{Static} and \emph{Frozen} on every metric. \emph{Warm-Start Continual} reaches the highest correction success ($79.2\%$) and, relative to \emph{Static}, reduces the API cost per correction by $12.6\%$ and the number of rollbacks by $23.4\%$. Freezing $\mathcal{M}_1$, in contrast, slightly increases the API cost over \emph{Static}, because rules that were not adapted to the new tasks add context and sometimes trigger in mismatched situations. The batch-level curves (Fig.~\ref{fig:selfimp-teacher}) show that online contrastive updates remove this overhead. The cost of \emph{Warm-Start Continual} falls from the Early batch to the Mid and Late batches, and it overtakes \emph{Cold-Start Continual} once the source rules have been adapted to the new tasks.

\begin{figure}[t]
\centering
\includegraphics[width=\columnwidth]{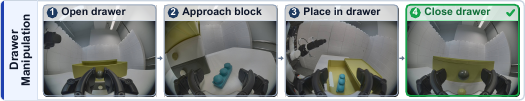}
\vspace{-7mm}
\caption{\textbf{Real-world rollout} of \texttt{Drawer Manipulation}.}
\label{fig:realworld-rollouts}
\vspace{-3mm}
\end{figure}

\begin{table}[!ht]
\centering
\caption{\textbf{Cross-task teacher transfer.} Results over 4 transfer tasks $\times$ 30 episodes. Corr.\ SR is in \%. Cost, Time, and Rew.\ (snapshot rollbacks) are averaged per verified correction, including failed attempts. Best in \textbf{bold}, second \underline{underlined}.}
\vspace{-2mm}
\label{tab:selfimp-frozen}
\scriptsize
\setlength{\tabcolsep}{1.6pt}
\setlength{\aboverulesep}{0pt}
\setlength{\belowrulesep}{0pt}
\setlength{\extrarowheight}{1.0pt}
\renewcommand{\arraystretch}{1.04}
\newcolumntype{G}{!{\color{GroupRule}\vrule width 0.5pt}}
\newcolumntype{S}{!{\color{SubRule}\vrule width 0.35pt}}
\begin{tabularx}{\columnwidth}{@{}lGYSYSYSY@{}}
\toprule
Teacher Variant & Corr.\,SR$\uparrow$ & Cost\,(\$)$\downarrow$ & Time\,(s)$\downarrow$ & Rew.$\downarrow$ \\
\midrule
Static (no library)                  & 75.8 & 1.23 & 1,766 & 14.0 \\
Warm-Start Frozen                    & 76.3 & 1.27 & 1,776 & \underline{12.5} \\
Cold-Start Continual                 & \underline{78.9} & \underline{1.11} & \textbf{1,490} & \underline{12.5} \\
\textbf{Warm-Start Continual (ours)} & \textbf{79.2} & \textbf{1.08} & \underline{1,598} & \textbf{10.7} \\
\bottomrule
\end{tabularx}
\vspace{-1mm}
\end{table}

\subsection{Real-World Evaluation}
\label{sec:exp-real}
\textbf{Platform and tasks.} For both tasks we use the same G2 dual-arm robot with OP3 grippers and control only the right arm, keeping the left arm, waist, and head at a fixed home posture. The policy observes three RGB views (head, left wrist, and right wrist) together with the joint state, and outputs absolute joint and gripper commands at 15\,Hz. We evaluate two tasks. In \texttt{Drawer Manipulation} (Fig.~\ref{fig:realworld-rollouts}), the robot opens the top drawer of a cabinet, grasps a block placed on the table at a random orientation, places it inside the drawer, and pushes the drawer closed. A trial counts as a full success only if the drawer ends closed with the block inside. In \texttt{Bowl Stacking}, the robot grasps the blue bowl by its rim, lifts it from the table, and nests it stably inside the pink bowl. Both tasks are long-horizon, and an early mistake such as a shallow grasp or a misaligned approach usually causes a failure several stages later. Recovering from such compounding failures is the setting CoEvoDAgger targets.

\textbf{Real2Sim2Real protocol.} Tree search requires simulator snapshots and exact replay, which a physical robot cannot provide. We therefore build digital twins of both tasks with Real2Worlds2Real~\cite{gu2026real2worlds2real}, matching the robot kinematics, camera viewpoints, and home posture to the physical setup, and run the full CoEvoDAgger loop in simulation. The simulated behavior-cloning (Sim BC) demonstrations are synthesized by the Astra agent of~\cite{gu2026real2worlds2real}, which watches a few teleoperation videos to infer the operator's strategy (\emph{e.g.}, parallel or tilted grasps and a horizontal drawer approach) and writes programs that generate demonstrations for new seeds. The $\pi_{0.5}$+Sim BC policy serves as the initial student in the twin. CoEvoDAgger collects recoveries from its failures and updates the student with the retention-aware recipe of Sec.~\ref{sec:method-student}. All teacher corrections are collected in simulation, and no human takeover is used on the physical robot.

\textbf{Baseline and metrics.} Policies trained only on simulated data transfer poorly to the physical robot, so both real-world policies are co-trained from $\pi_{0.5}$ with the same set of real teleoperation demonstrations and simulated demonstrations. The baseline (\emph{Co-train}) uses only these demonstrations, and CoEvoDAgger additionally includes the simulated recovery trajectories, so the difference isolates the contribution of the recovery data. We report end-to-end success (\emph{Full}) and conditional stage success, where each stage is scored only over trials that completed the preceding stage. Simulation results use 100 trials for \texttt{Drawer} and 300 for \texttt{Bowl Stacking}, and each real-world policy is evaluated for 10 trials per task from matched initial placements.

\textbf{Results (Table~\ref{tab:realworld}).}
In simulation, CoEvoDAgger raises the Full SR of $\pi_{0.5}$+Sim BC by $+28.0$\,pp on \texttt{Drawer} (69.0\% vs.\ 41.0\%) and by $+14.7$\,pp on \texttt{Bowl Stacking} (22.0\% vs.\ 7.3\%), and it improves every \texttt{Bowl} stage. The largest drawer gain is in \texttt{Place} ($+22.7$\,pp), which is the weakest stage of the base policy.
On the physical robot, CoEvoDAgger completes 20.0\% of \texttt{Drawer} episodes, while Co-train completes none. Co-train usually opens the drawer (90.0\%) but rarely secures the block, reaching only 22.2\% conditional \texttt{Grasp} and 0.0\% \texttt{Place}. CoEvoDAgger raises these to 60.0\% and 66.7\%, and every trial that placed the block also closed the drawer. On \texttt{Bowl Stacking}, CoEvoDAgger raises \texttt{Grasp} from 30.0\% to 50.0\%, but neither policy completes a stable stack.
CoEvoDAgger opens the real drawer less reliably than Co-train (50.0\% vs.\ 90.0\%), even though it opens the drawer in every simulated trial. We attribute this drop and the remaining stacking failures to the sim-to-real gap in contact and handle geometry, because corrections collected in the twin cannot cover failures that arise only on hardware. Overall, recovery data collected entirely in simulation improves the later, harder stages of long-horizon tasks on a physical robot.

\begin{table}[!ht]
\centering
\caption{\textbf{Simulation and real-world success rates (\%).} \textbf{Full} is end-to-end success over all trials. Each stage is scored over the trials that completed the preceding stage. Simulation uses 100 \texttt{Drawer} and 300 \texttt{Bowl Stacking} trials, and the real world uses 10 trials per policy and task.}
\vspace{-2mm}
\label{tab:realworld}
\scriptsize
\setlength{\tabcolsep}{1.2pt}
\setlength{\aboverulesep}{0pt}
\setlength{\belowrulesep}{0pt}
\setlength{\extrarowheight}{1.0pt}
\renewcommand{\arraystretch}{1.04}
\newcolumntype{G}{!{\color{GroupRule}\vrule width 0.5pt}}
\newcolumntype{S}{!{\color{SubRule}\vrule width 0.35pt}}
\begin{tabularx}{\columnwidth}{@{}lGYSYSYSYSYGYSYSY@{}}
\toprule
& \multicolumn{5}{cG}{Drawer Manipulation (\%$\uparrow$)} & \multicolumn{3}{c}{Bowl Stacking (\%$\uparrow$)} \\
\cmidrule{2-9}
Policy & \textbf{Full} & Open & Grasp & Place & Close & \textbf{Full} & Grasp & Stack \\
\midrule
Sim:\ $\pi_{0.5}$+Sim BC
  & 41.0 & 89.0 & \textbf{97.8} & 58.6 & 80.4
  & 7.3 & 39.3 & 18.6 \\
Sim:\ \textbf{+CoEvoDAgger}
  & \textbf{69.0} & \textbf{100.0} & 91.0 & \textbf{81.3} & \textbf{93.2}
  & \textbf{22.0} & \textbf{71.0} & \textbf{31.0} \\
\midrule
Real:\ Co-train (w/o DAgger)
  & 0.0 & \textbf{90.0} & 22.2 & 0.0 & 0.0
  & 0.0 & 30.0 & 0.0 \\
Real:\ \textbf{CoEvoDAgger}
  & \textbf{20.0} & 50.0 & \textbf{60.0} & \textbf{66.7} & 100.0
  & 0.0 & \textbf{50.0} & 0.0 \\
\bottomrule
\end{tabularx}
\vspace{-3mm}
\end{table}

%% file: tex/5_conclu.tex
\section{Conclusion}
\label{sec:conclusion}
We presented \textbf{CoEvoDAgger}, an agentic DAgger framework that co-evolves an imperfect LLM-based teacher and a standalone VLA student without online human supervision. A reversible exploration tree lets the teacher try local repairs, backtrack from failed ones, and hand control back to the student as soon as the student can continue, so recovered trajectories stay close to the student's own distribution. The same tree serves both learners. Its successful paths train the student through agentic, retention-aware fine-tuning, and the contrast between its successful and failed branches updates the teacher's library $\mathcal{M}_k$ of rules and executable skills while the teacher model's weights stay frozen. On RoboCasa365, this design recovers more failures at lower API cost than recovery without branching or handback. The continually updated library also transfers to unseen tasks more efficiently than a static or frozen library. The resulting student improves target-task success in seen and held-out kitchens without forgetting held-out retention tasks. Through digital-twin training, the gains carry over to long-horizon manipulation on a physical robot.

\textbf{Limitations.} CoEvoDAgger relies on simulator snapshots and exact replay, so a real-world task must first be reconstructed as a digital twin before the teacher can correct it. Failures that arise only from the sim-to-real gap, such as the lower real-world drawer-opening rate, lie outside the corrections the loop can collect. Our experiments cover two DAgger rounds with a single student architecture, and whether the co-evolution keeps improving the student and the teacher over many more rounds remains an open question.